\documentclass[10pt,twocolumn,letterpaper]{article}
\usepackage[pagenumbers]{cvpr}
\usepackage[T1]{fontenc}
\definecolor{cvprblue}{rgb}{0.21,0.49,0.74}
\usepackage[pagebackref,breaklinks,colorlinks,allcolors=cvprblue]{hyperref}

\newcommand{\looktoken}{\ensuremath{\langle\mathrm{LOOK}\rangle}}
\newcommand{\paperheading}[1]{\par\noindent\textbf{#1}\enspace\ignorespaces}
\newsavebox{\papertablebox}
\newcommand{\paperinputtable}[1]{%
  \begingroup
  \let\paperoriginalfloat\table
  \let\paperoriginalendfloat\endtable
  \expandafter\let\expandafter\paperoriginalwidefloat\csname table*\endcsname
  \expandafter\let\expandafter\paperoriginalendwidefloat\csname endtable*\endcsname
  \renewenvironment{table}[1][t]{\paperoriginalfloat[tbp]}{\paperoriginalendfloat}%
  \renewenvironment{table*}[1][t]{\paperoriginalwidefloat[tbp]}{\paperoriginalendwidefloat}%
  \let\paperoriginaltabular\tabular
  \let\paperoriginalendtabular\endtabular
  \renewenvironment{tabular}{%
    \begin{lrbox}{\papertablebox}\paperoriginaltabular
  }{%
    \paperoriginalendtabular\end{lrbox}%
    \ifdim\wd\papertablebox>\linewidth
      \resizebox{\linewidth}{!}{\usebox{\papertablebox}}%
    \else\usebox{\papertablebox}\fi
  }%
  \input{#1}%
  \endgroup
}

\title{CT Reasoning with Fewer Visual Tokens through Adaptive 3D Inspection}
\author{Zhipeng Tang\textsuperscript{1}\quad
Wuao Liu\textsuperscript{1}\quad
Benlu Wang\textsuperscript{1}\quad
Jiaqing Yu\textsuperscript{2}\quad
Juncheng Huang\textsuperscript{3}\\
Chin Siang Ong\textsuperscript{4}\quad
Hong Yu\textsuperscript{5}\quad
Zonghai Yao\textsuperscript{5}\quad
Erik Learned-Miller\textsuperscript{1}\\[0.5em]
\textsuperscript{1}University of Massachusetts Amherst\quad
\textsuperscript{2}Qingdao University\quad
\textsuperscript{3}National University of Singapore\\
\textsuperscript{4}Yale University\quad
\textsuperscript{5}University of Massachusetts Lowell}
\hypersetup{pdfauthor={Zhipeng Tang, Wuao Liu, Benlu Wang, Jiaqing Yu, Juncheng Huang, Chin Siang Ong, Hong Yu, Zonghai Yao, Erik Learned-Miller},pdftitle={CT Reasoning with Fewer Visual Tokens through Adaptive 3D Inspection}}

\begin{document}
\maketitle

\begin{abstract}
Interpreting computed tomography (CT) requires both whole-volume context and fine detail of abnormalities occupying only a small fraction of the scan. Whole-volume encoding in existing CT vision-language models (VLMs) faces a dilemma: coarse sampling saves visual tokens but may obscure small abnormalities, whereas fine sampling preserves detail but incurs a high token cost across the entire volume. With visual input fixed before reasoning, these models also cannot revisit the scan for detail as needed. Inspired by radiologists' practice of surveying a scan before inspecting selected regions closely, we introduce ReViCT, a native 3D VLM with adaptive 3D inspection. ReViCT first reads the entire CT coarsely, then returns to the original scan during reasoning to inspect selected regions with finer 3D sampling, acquiring detail only where closer examination is needed. Across six CT question-answering tasks, ReViCT outperforms the compared general-purpose, closed-source, and medical VLMs, and is also more accurate than fine-tuned whole-volume encoding with the same backbone. On LIDC-IDRI nodule presence, where coarse sampling may obscure the target, it reaches $0.949$ AUROC against $0.808$ for the best of these VLMs, while reducing the visual tokens of whole-volume encoding from $13{,}824$ to $3{,}456$, a quarter of the original count. For nodules smaller than $6$\,mm, whose identification especially depends on fine spatial detail, sampling the inspected regions at $1$\,mm instead of $4$\,mm improves AUROC by $0.17$. These results show that acquiring fine 3D detail where needed is more effective than sampling the entire CT more finely.
\end{abstract}

\begin{figure*}[!t]
  \centering
  \includegraphics[width=\dimexpr\textwidth-0.8pt\relax]{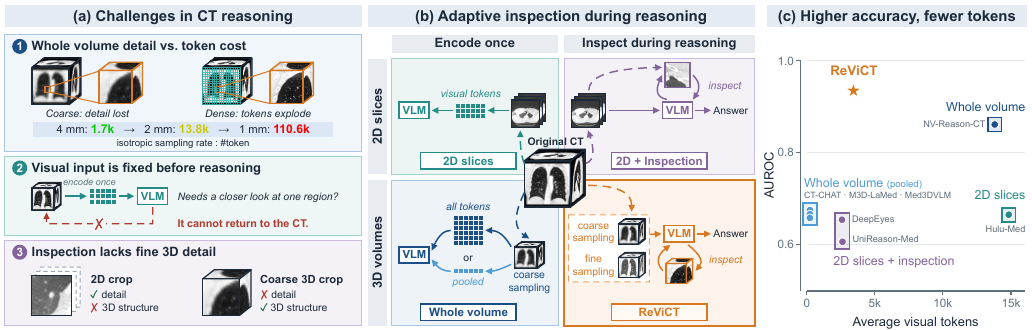}
  \caption{\textbf{Adaptive 3D inspection for CT.} \textbf{(a) Motivation:} (1) reading the whole CT in fine detail takes too many visual tokens; (2) a model that encodes the CT only once cannot go back for a closer look; (3) methods that can look again still miss fine 3D detail. \textbf{(b) Methods compared:} existing methods encode 2D slices or the whole volume once, or inspect 2D crops during reasoning; ReViCT reads the CT coarsely, then returns to the original CT to inspect selected 3D regions in fine detail. \textbf{(c) Their results compared:} each method answers whether a lung region contains a nodule on LIDC-IDRI; we plot its AUROC against the average number of visual tokens per question. ReViCT reaches $0.93$ with $3.5$k tokens. The only method that comes close in accuracy, whole-volume encoding without pooling, needs four times as many visual tokens. The others, whether they pool the volume, encode 2D slices, or inspect 2D crops, stay below $0.68$.}
  \label{fig:teaser}
  \label{fig:3d_inspection}
\end{figure*}

\section{Introduction}
\label{sec:introduction}

Computed tomography (CT) is central to diagnostic imaging, representing anatomy in three dimensions. A CT scan typically contains hundreds of axial slices, yet clinically significant abnormalities may occupy only a small fraction of the volume. Interpreting CT therefore requires both the context of the entire volume and the fine detail of small abnormalities. Beyond task-specific models for lesion detection \cite{setio2017validation,baumgartner2021nndetection}, anatomical segmentation \cite{wasserthal2023totalsegmentator,isensee2021nnu}, and lung cancer risk prediction \cite{ardila2019end}, vision-language models (VLMs) support more flexible, language-based CT interpretation \cite{wu2025towards,bai2024m3dadvancing3dmedical,hamamci2026generalist,blankemeier2026merlin,xin2025med3dvlmefficientvisionlanguagemodel}. They encode the CT as visual tokens that a language model uses to answer questions. A central problem for CT VLMs is how to provide the detail that a question needs within a limited number of visual tokens.

Existing CT VLMs take either 2D slices or 3D volumes as visual input (\cref{fig:teaser}(b)). With 2D slices, some models sample slices and encode them once, so that the visual input is fixed before the language model interprets the scan \cite{sellergren2026medgemma,jiang2025hulu}. Others inspect selected regions during reasoning \cite{liu2026segmentation,wang20263dmedagent,roschewitz2026radagent,shen2026medopenclaw}, as general-domain systems do for 2D images \cite{wu2023vguidedvisualsearch,zheng2026deepeyesincentivizingthinkingimages,zhang2025adaptivechainoffocusreasoningdynamic}; UniReason-Med, for instance, re-encodes crops of a downsampled slice sequence \cite{chen2026unireason}. Re-encoding focuses the model on the selected region and, when the crop is taken from a higher-resolution image, adds finer detail. With 3D volumes, native 3D VLMs encode the volume directly, often reducing spatial resolution or pooling features into fewer tokens \cite{wu2025towards,bai2024m3dadvancing3dmedical,hamamci2026generalist}. Recent models such as NV-Reason-CT preserve richer 3D spatial structure \cite{wald2026comprehensive,agrawal2025pillar,myronenko2026nv}, but still encode the entire CT only once, at a fixed isotropic voxel spacing; we call this whole-volume encoding. Three challenges remain (\cref{fig:teaser}(a)).

First, whole-volume encoding preserves 3D structure, but its token cost grows rapidly with detail. For models retaining spatial visual tokens, halving the voxel spacing along each axis increases the token count eightfold. Coarse sampling of the entire CT therefore saves visual tokens but may obscure small abnormalities, whereas fine sampling preserves detail but incurs a high token cost across the entire volume \cite{suprijadi2026resolution,fang2026photon}.

Second, the detail lost to coarse sampling cannot be recovered during reasoning. Models that encode once, whether from 2D slices or 3D volumes, fix their visual input before reasoning begins, yet which regions require finer detail depends on the question and on what the model finds as it reasons. Once the scan is encoded, these models cannot return to the original CT for closer examination.

Third, inspection during reasoning can supply detail where it is needed, but in CT no method yet inspects 3D regions in finer detail. Slice-based methods inspect 2D crops, which cannot show how a finding extends across adjacent slices; observations from slices inspected one at a time are difficult to align and combine. In 3D, no existing method focuses on a selected region while acquiring finer detail \cite{chen2026unireason,li2026tumorchain}.

Radiologists' reading practice suggests a way to address these challenges. Visual search studies describe a global--focal strategy in which readers survey an image for suspicious regions and then inspect them closely \cite{gandomkar2019visual,van2017visual,kundel2007holistic}. Satisfaction-of-search research emphasizes continued inspection after an abnormality is found \cite{berbaum2013satisfaction,busby2018bias}. These findings motivate CT VLMs that interleave reasoning with inspection: the model surveys the scan, inspects regions requiring closer attention, and continues reasoning with newly acquired observations.

We introduce ReViCT, a native 3D VLM that adaptively inspects CT during reasoning (\cref{fig:teaser}). Following radiologists' progression from a broad survey to closer examination, ReViCT first reads the CT with coarser isotropic sampling to establish anatomical context. During reasoning, it selects a region, samples that region from the original CT at finer voxel spacing, encodes it in 3D, and inserts the resulting visual tokens into ongoing reasoning. This design addresses the three challenges in turn. Finer sampling is spent only on the selected regions, so the token cost no longer grows with the detail of the entire CT. The regions are selected during reasoning, so ReViCT can return to the original CT, repeatedly, whenever closer examination is needed. Each region is sampled in 3D from the original CT, so inspection focuses the model on it in 3D and adds detail missing from the initial coarser sampling. To choose where to inspect, ReViCT scores the initial visual tokens, each corresponding to a small 3D region of the CT, against the current reasoning state \cite{chen2026mint,cao2026thinking}.

We evaluate ReViCT on six question types using LIDC-IDRI and ReXGroundingCT, with LNDb \cite{pedrosa2019lndb} as an out-of-distribution cohort. The questions cover the presence, type, size, and attributes of findings, reasoning over two regions, and search within a larger region. On all six, ReViCT outperforms every compared general-purpose, closed-source, and medical VLM in \cref{tab:main_results}, whether it encodes 2D slices once, inspects 2D crops during reasoning, or encodes the whole volume, and its advantage holds on the out-of-distribution cohort. For the presence of pulmonary nodules, small abnormalities that coarser sampling may obscure, ReViCT reaches $0.949$ AUROC on LIDC-IDRI against $0.808$ for the best of these VLMs, and both focusing and finer detail contribute. Relative to answering from the initial coarser sampling alone, focusing on selected regions cropped from that sampling, which adds no finer detail, improves ReViCT's AUROC by $0.14$; sampling the regions from the original CT, which adds finer detail, improves it by a further $0.12$, and by $0.17$ for nodules smaller than $6$\,mm. Compared with whole-volume encoding using the same backbone, ReViCT scores higher on all six question types while using a quarter to less than half of the visual tokens. The models that use fewer visual tokens fall far behind: ReViCT scores $0.10$ to $0.43$ higher on every question type, reaching up to twice their accuracy (\cref{tab:main_results}).

Our contributions are threefold. \textbf{(1)} We introduce adaptive 3D inspection during reasoning: a native 3D VLM returns to the original CT, focusing on selected regions in 3D and acquiring finer detail only where needed. \textbf{(2)} We show what makes such inspection effective in CT: focusing on selected regions in 3D improves accuracy even without finer detail, and adding finer detail from the original CT improves it further, most for small nodules. \textbf{(3)} Across six CT question types, ReViCT outperforms all compared general-purpose, closed-source, and medical VLMs, and surpasses whole-volume encoding with the same backbone while using a quarter to less than half of its visual tokens.

\section{Related Work}
\label{sec:relatedwork}

\noindent\textbf{Visual tokens in CT VLMs.} Visual tokens largely determine the cost of a VLM \cite{chen2024image,yang2026visionziplongerbetternecessary}, and this cost is especially high for volumetric CT \cite{fang2026photon,suprijadi2026resolution}. Existing CT VLMs therefore reduce their visual input before reasoning begins: some pool volumetric features into fewer tokens \cite{bai2024m3dadvancing3dmedical,hamamci2026generalist,xin2025med3dvlmefficientvisionlanguagemodel}, while others sample 2D slices \cite{sellergren2026medgemma,jiang2025hulu}. NV-Reason-CT keeps the full token grid at a fixed voxel spacing \cite{myronenko2026nv}, and HoloCT adds a finer encoding of the foreground to global context \cite{xie20263dfoundationmodelunifying}. In all of them, the visual input is fixed in advance. ReViCT builds on NV-Reason-CT but decides during reasoning where finer detail is needed, and spends visual tokens on it only in the regions it inspects.

\noindent\textbf{Selective inspection during reasoning.} Selective inspection during reasoning was first developed for general 2D images. DeepEyes and Chain-of-Focus generate text coordinates for a region and continue reasoning with its re-encoded crop \cite{zheng2026deepeyesincentivizingthinkingimages,zhang2025adaptivechainoffocusreasoningdynamic}. AdaptVision starts from a low-resolution image and requests a high-resolution crop only when needed, to save visual tokens \cite{lin2026adaptvision}. MINT-CoT instead selects visual tokens and reinserts these already encoded tokens into reasoning \cite{chen2026mint}. In CT, UniReason-Med generates 3D boxes as text and re-encodes crops of a downsampled slice sequence \cite{chen2026unireason}, and CT Appearance Reasoning inspects regions within a single slice \cite{liu2026segmentation}. Agent systems examine slices through external tools \cite{wang20263dmedagent,roschewitz2026radagent,shen2026medopenclaw}, and TumorChain returns to 3D features that were already encoded \cite{li2026tumorchain}. ReViCT differs from these methods in two ways. First, it inspects in 3D, capturing the structure of a finding beyond a single 2D view. Second, it adds finer detail rather than only focusing on already encoded content: the visual tokens it inserts are encoded from regions sampled anew from the original CT, not reinserted or re-encoded from a downsampled input. We further show that both focusing and finer detail contribute in 3D CT, extending analyses of 2D images \cite{thapa2024dragonfly}.

\section{Method}
\label{sec:method}

\label{sec:method:overview}

To answer a question $q$ about a CT volume $V$ with known spatial geometry, ReViCT performs targeted 3D inspections during reasoning.
Inspired by selective inspection during CT reading \cite{drew2013scanners}, it first constructs a global volume $V_0$ from $V$ to establish anatomical context before examining selected regions in greater detail.
A 3D encoder converts this global volume into a spatial grid of visual tokens that preserve its 3D spatial layout and provide the initial reasoning context.

During reasoning, the model uses the question and what it has already observed to select a region for closer inspection of finer local details.
It then returns to $V$ to sample a \emph{local volume} of that region.
We encode this local volume with the same encoder and insert its visual tokens into ongoing reasoning as new local visual evidence.
Subsequent reasoning can interpret these tokens and form detailed observations of the selected region.
The model then decides whether to inspect further and add new local evidence to the existing context, or to produce its final answer.

\subsection{Reasoning-time 3D Evidence Acquisition}
\label{sec:method:acquisition}

 Given the question $q$ and source CT volume $V$, ReViCT constructs the global volume $V_0$ from $V$ at isotropic voxel spacing $s_0$, retaining $V$ for subsequent inspections.
A shared visual encoding module $\mathcal E$, comprising a 3D encoder and a projector, maps $V_0$ to a spatial grid of visual tokens in the language model's embedding space.
These visual tokens retain their 3D grid positions and are supplied with explicit 3D positional information.
The global visual tokens $Z_0=\mathcal E(V_0)$ and $q$ form the language model's initial conditioning context $\mathcal C_0$.

Conditioned on $\mathcal C_0$, the language model begins reasoning and may request closer inspection of selected regions.
A \emph{3D inspection}, or simply \emph{inspection}, acquires and encodes a selected local volume sampled at finer voxel spacing.

For the $t$-th inspection, the model generates a special $\looktoken$ token to request a local volume. Its hidden state determines a physical center $\mathbf c_t$ in $V$, as described in \cref{sec:method:selection}.
Around this center, we sample a cubic region from $V$ with physical side length $L$ and isotropic voxel spacing $s_{\ell}<s_0$.
Let $\mathcal R$ denote this sampling operation.
The local volume $V_t$ and its visual tokens $Z_t$ are obtained as
\begin{equation}
\begin{aligned}
V_t &= \mathcal R(V,\mathbf c_t;L,s_{\ell}),\\
Z_t &= \mathcal E(V_t).
\end{aligned}
\label{eq:source_read}
\end{equation}

Each inspection extends the conditioning context used for reasoning.
Let $\mathcal C_{t-1}$ denote the context before the $t$-th inspection request.
We add the new local visual tokens $Z_t$ to this context; subsequent reasoning can generate a textual observation $o_t$ of the selected region.
The updated context $\mathcal C_t$ retains both the visual tokens and the observation.
Using $\oplus$ for sequence concatenation, the update is
\begin{equation}
\mathcal C_t
=
\mathcal C_{t-1}
\oplus [\,\looktoken,\ Z_t,\ o_t\,].
\label{eq:context_update}
\end{equation}

Reasoning then continues conditioned on $\mathcal C_t$.
Each further inspection repeats the same process using $\mathcal C_t$ as the current context, accumulating visual tokens and observations until the model decides to answer.

\subsection{ Selecting Inspection Locations}
\label{sec:method:selection}

The global visual tokens $Z_0$ encode $V_0$ with explicit 3D positional information.
Each token corresponds to one \emph{global grid cell}, a small 3D region of neighboring voxels in $V_0$.
The known geometry of $V_0$ locates each cell in the physical coordinate system of the source CT volume $V$.
Let $N_0$ denote the number of cells, indexed by $i$.
When the language model first processes $Z_0$, we retain the hidden state $\mathbf h_i^0$ at each token position to represent cell $i$ for selection.

For the $t$-th $\looktoken$ request during reasoning, the language model computes the hidden state $\mathbf h_t$ at this token from the current context $\mathcal C_{t-1}$.
This context retains $q$, $Z_0$, and all earlier local visual tokens and observations.
A selection head compares $\mathbf h_t$ with the retained cell states $\mathbf h_i^0$ to choose where to inspect.

Learned matrices $W_q$ and $W_k$ project the request state $\mathbf h_t$ and cell state $\mathbf h_i^0$ into a shared feature space.
A hat denotes normalization of the projected vectors to unit length.
Their dot product measures the match between the current request and the cell.
We scale this value by a learned $\alpha>0$ and apply the sigmoid $\sigma$ to obtain $p_{t,i}$, the independent selection probability for cell $i$ at inspection $t$:
\begin{equation}
p_{t,i}
=
\sigma\!\left(
\alpha
\left\langle
\widehat{W_q\mathbf h_t},
\widehat{W_k\mathbf h_i^0}
\right\rangle
\right).
\label{eq:selection_scores}
\end{equation}

For each new request, we recompute $p_{t,i}$ from $\mathbf h_t$, which reflects the updated reasoning context $\mathcal C_{t-1}$, while $\mathbf h_i^0$ remain fixed from the initial processing of $Z_0$.

To determine the center $\mathbf c_t$ of the local volume for the $t$-th inspection, we select $k$ global grid cells with high probabilities $p_{t,i}$.
To avoid repeated selection, we maintain an index set $\mathcal M_{t-1}$ of cells excluded by earlier inspections; initially $\mathcal M_0=\varnothing$, since none has occurred.

The operator $\operatorname{TopK}$ returns the indices $\mathcal S_t$ of the $k$ highest-scoring cells outside $\mathcal M_{t-1}$:
\begin{equation}
\mathcal S_t
=
\operatorname{TopK}_{i\notin\mathcal M_{t-1}}
(p_{t,i};k).
\label{eq:cell_selection}
\end{equation}

We form the smallest axis-aligned 3D box enclosing the cells indexed by $\mathcal S_t$ and take its center.
Using the known spatial correspondence between $V_0$ and $V$, we map this center to physical coordinates in $V$ to obtain $\mathbf c_t$.
We then sample the local volume $V_t$ from $V$ around $\mathbf c_t$ at the finer isotropic voxel spacing $s_{\ell}$ and encode it into local visual tokens $Z_t$ as in \cref{eq:source_read}.

After inspection, we form $\mathcal M_t$ by adding to $\mathcal M_{t-1}$ the selected indices $\mathcal S_t$ and indices of cells whose physical centers lie inside $V_t$.

\subsection{Training and Supervision}
\label{sec:method:training}

We use supervised fine-tuning on reasoning sequences conditioned on $q$ and the global visual tokens $Z_0$.
Each sequence interleaves inspection requests $\looktoken$, local visual tokens $Z_t$, and observations $o_t$ when present; this interleaving can repeat before the final answer.
Our training annotations specify where each inspection should be made. 

We supervise the generation of inspection requests, observations, and the final answer using autoregressive cross-entropy.
Let $\mathcal J$ denote these output-token positions in the training sequence.
At each position $j\in\mathcal J$, $u_j$ is the target token and $\mathcal H_j$ contains the preceding text and visual tokens.
With $\theta$ denoting the trainable parameters and $p_\theta$ the next-token distribution, the text loss is
\begin{equation}
\mathcal L_{\mathrm{text}}
=
-\frac{1}{|\mathcal J|}
\sum_{j\in\mathcal J}
\log p_\theta(u_j\mid\mathcal H_j).
\label{eq:text_loss}
\end{equation}

The local visual tokens $Z_t$ are masked from $\mathcal L_{\mathrm{text}}$.

 The selection loss below supervises the choice of the local volume $V_t$.

Our training data specify the region that each $\looktoken$ request should inspect.
To supervise the model's selection of global grid cells, we assign a label to each cell.
For inspection $t$, cells in the annotated region receive $y_{t,i}=1$, and all others receive $y_{t,i}=0$.
These labels supervise $p_{t,i}$, encouraging higher probabilities within the annotated region.
For a training sequence with $K$ inspections over $N_0$ global grid cells, we use positive-class balancing weights $w_t$ and define the class-balanced binary cross-entropy (BCE) loss $\mathcal L_{\mathrm{sel}}$ as
\begin{equation}
\begin{aligned}
\mathcal L_{\mathrm{sel}}
&=
-\frac{1}{K N_0}\sum_{t=1}^{K}\sum_{i=1}^{N_0}
\Big[
w_t y_{t,i}\log p_{t,i}\\
&\hspace{4em}
+(1-y_{t,i})\log(1-p_{t,i})
\Big].
\end{aligned}
\label{eq:selection_loss}
\end{equation}

We combine the text and selection losses with a weight $\lambda>0$:
\begin{equation}
\mathcal L=\mathcal L_{\mathrm{text}}+\lambda\mathcal L_{\mathrm{sel}}.
\label{eq:joint_loss}
\end{equation}
The shared visual encoding module $\mathcal E$, language model, and selection head are fine-tuned jointly.

\section{Experiments}
\label{sec:experiments}

\subsection{Experimental Setup}
\label{sec:implementation}
\label{sec:setup}

\paperheading{Backbone.}
Our base 3D vision--language model is NV-Reason-CT \cite{myronenko2026nv}.
It combines a Primus 3D encoder pretrained through COLIPRI \cite{wald2026comprehensive} with a Qwen3.5-4B language model \cite{qwen35}.
In its original configuration, NV-Reason-CT encodes the entire CT at $2$\,mm isotropic voxel spacing into $13{,}824$ visual tokens.
ReViCT reuses its visual encoder and projector to encode both the global volume $V_0$ and each local volume $V_t$.

\paperheading{Volumetric inputs.}
The global volume $V_0$ covers a cubic physical field of view in the source CT $V$: $384$\,mm along each axis at isotropic voxel spacing $s_0=4$\,mm.
Each local volume $V_t$ has one quarter of $V_0$'s side length and therefore $1/64$ of its physical volume.
We sample this smaller field of view at $s_{\ell}=1$\,mm, providing four times finer sampling along each axis while retaining the same visual-token count of $1{,}728$ for either volume.

\label{sec:datasets}
\paperheading{Datasets.}
We train our main model on LIDC-IDRI (LIDC) \cite{armato2011lung} and ReXGroundingCT (ReX) \cite{baharoon2026rexgroundingct}.
LIDC provides radiologist annotations of pulmonary nodules and their size, calcification, spiculation, and texture.
ReX provides 3D finding masks on CT-RATE, a public dataset pairing non-contrast chest CT with radiology reports \cite{hamamci2026generalist}.
These masks extend the annotated findings to consolidation or atelectasis, ground-glass opacity, and pleural effusion or thickening.
Training, development, and test sets are mutually disjoint at the patient level.
Our main ReX test cohort uses CT-RATE's official validation patients, outside the reported CT-RATE training splits of NV-Reason-CT and COLIPRI.

Our training cohort comprises $452$ LIDC and $2{,}450$ ReX volumes ($2{,}902$ total).
The full task pool contains $151{,}676$ examples across six question types.
For out-of-distribution (OOD) evaluation, we use $172$ chest CT scans from LNDb, a Portuguese dataset with nodule annotations \cite{pedrosa2019lndb}. These scans are excluded from task fine-tuning.

\paperheading{Questions and metrics.}
\label{sec:evaluation}
We evaluate six question types.
 Regional Presence asks whether a specified region contains the queried finding, evaluated by AUROC.
 Finding Type asks which category of finding a region contains, scored by balanced accuracy.
 Nodule Size predicts the diameter range, scored by accuracy;
 Nodule Attributes describes texture, calcification, and spiculation, scored by their mean balanced accuracy.
 Two-place Reasoning asks whether each of two regions contains a nodule, with accuracy requiring both judgments to be correct.
 Regional Search asks whether a finding occurs within a larger region.
Regional Presence uses a given inspection location; the other question types require ReViCT to select where to inspect during reasoning.
\par

\subsection{Main Results}
\label{sec:main_results}
\label{sec:local_reading}
\label{sec:external}

We compare ReViCT with existing VLMs (\cref{tab:main_results}).
The comparison includes general-purpose VLMs, medical VLMs, closed models, and specialist nodule tools, covering different CT input formats and degrees of medical specialization.
Since ReViCT directly encodes CT volumes in 3D, we use our training questions to fine-tune medical VLMs in our comparison that also use native 3D encoders and provide public training code.
We also fine-tune two slice-based models: Hulu-Med encodes CT slices once, whereas UniReason-Med selects and re-encodes crops during reasoning.
Released UniReason-Med's official loop yields no valid crop box; supplying the queried box still gives near-chance performance. We therefore omit the released checkpoint from \cref{tab:main_results}.

\begin{table*}[t]
\caption{Comparison with existing VLMs and specialist nodule tools. Rows use the same questions except $\star$ entries, evaluated only on nodule search questions because these tools do not detect other findings. Superscripts denote 2D CT-slice or 3D volumetric visual input. Mean tokens is the average visual-token count per question (k = $1{,}000$ tokens); identical visual inputs count once per question (\cref{sec:inspection_analysis}). $\S$: API-reported input tokens, including text. Token counts do not apply to specialist tools. Among VLMs, bold and underline mark the best and second-best scores. $\dagger$: Two-place Reasoning asks whether each of two regions contains a nodule; marked entries combine separate presence predictions for the two regions. $\ddagger$: these tools were trained using LIDC-IDRI, so their LIDC scores may be inflated by training--test overlap. }
\label{tab:main_results}
\centering
\small
\newcommand{\ctinputtype}[1]{\textsuperscript{\scriptsize\color{black!60}#1}}
\setlength{\tabcolsep}{3.2pt}
\begin{tabular}{@{}lccccccccc@{}}
\toprule
 & & \multicolumn{2}{c}{Regional Presence} & \multicolumn{2}{c}{Regional Search} & Two-place & Size & Attributes & Finding Type \\
 & & \multicolumn{2}{c}{\footnotesize AUROC $\uparrow$} & \multicolumn{2}{c}{\footnotesize bal.\ acc.\ $\uparrow$} & {\footnotesize acc.\ $\uparrow$} & {\footnotesize acc.\ $\uparrow$} & {\footnotesize bal.\ acc.\ $\uparrow$} & {\footnotesize bal.\ acc.\ $\uparrow$} \\
\cmidrule(lr){3-4}\cmidrule(lr){5-6}
Model & Mean tokens & LIDC & ReX nod. & LIDC & ReX & LIDC & LIDC & LIDC & ReX \\
\midrule
\multicolumn{10}{@{}l}{\emph{Reasoning-time inspection (ours)}} \\
\textbf{ReViCT}\,\ctinputtype{3D} & 4.0k & $\mathbf{0.949}$ & $\mathbf{0.864}$ & $\mathbf{0.860}$ & $\mathbf{0.753}$ & $\mathbf{0.860}$ & $\mathbf{0.787}$ & $\mathbf{0.849}$ & $\mathbf{0.536}$ \\

\midrule
\multicolumn{10}{@{}l}{\emph{General-purpose VLMs}} \\
Qwen3.5-4B\,\ctinputtype{2D} \cite{qwen35} & 19.3k & $0.696$ & $0.584$ & $0.647$ & $0.620$ & $0.277$ & $0.327$ & $0.508$ & $0.276$ \\
Qwen3-VL-8B\,\ctinputtype{2D} \cite{bai2025qwen3} & 19.3k & $0.600$ & $0.472$ & $0.567$ & $0.540$ & $0.303$ & $0.300$ & $0.493$ & $0.238$ \\
\midrule
\multicolumn{10}{@{}l}{\emph{Closed models}} \\
gpt-6-luna\,\ctinputtype{2D} & 25.1k\textsuperscript{\S} & $0.687$ & $0.592$ & $0.693$ & $0.647$ & $0.360$ & \underline{$0.580$} & $0.644$ & $0.279$ \\
Claude Opus 5.5\,\ctinputtype{2D} & 30.0k\textsuperscript{\S} & \underline{$0.808$} & $0.662$ & \underline{$0.727$} & $0.687$ & \underline{$0.447$} & $0.480$ & \underline{$0.660$} & $0.378$ \\
\midrule
\multicolumn{10}{@{}l}{\emph{Released medical VLMs}} \\
MedGemma 1.5 4B\,\ctinputtype{2D} \cite{sellergren2026medgemma} & 16.4k & $0.503$ & $0.499$ & $0.627$ & $0.540$ & $0.340$ & $0.340$ & $0.517$ & $0.200$ \\
Hulu-Med-4B\,\ctinputtype{2D} \cite{jiang2025hulu} & 14.7k & $0.551$ & $0.466$ & $0.513$ & $0.500$ & $0.253$ & $0.293$ & $0.510$ & $0.200$ \\
CT-CHAT 8B\,\ctinputtype{3D} \cite{hamamci2026generalist} & 0.26k & $0.547$ & $0.522$ & $0.507$ & $0.427$ & $0.250$ & $0.420$ & $0.521$ & $0.230$ \\
Med3DVLM-7B\,\ctinputtype{3D} \cite{xin2025med3dvlmefficientvisionlanguagemodel} & 0.26k & $0.464$ & $0.459$ & $0.493$ & $0.487$ & $0.273$ & $0.360$ & $0.478$ & $0.184$ \\
M3D-LaMed-Phi-3-4B\,\ctinputtype{3D} \cite{bai2024m3dadvancing3dmedical} & 0.26k & $0.537$ & $0.588$ & $0.500$ & $0.520$ & $0.250$ & $0.347$ & $0.482$ & $0.173$ \\
\midrule
\multicolumn{10}{@{}l}{\emph{Fine-tuned medical VLMs}} \\
UniReason-Med, fine-tuned \cite{chen2026unireason}\,\ctinputtype{2D} & 2.7k & $0.606$ & $0.593$ & $0.500$ & $0.560$ & $0.280$\textsuperscript{$\dagger$} & $0.327$ & $0.500$ & $0.306$ \\
Hulu-Med-4B, fine-tuned\,\ctinputtype{2D} \cite{jiang2025hulu} & 14.7k & $0.665$ & $0.751$ & $0.647$ & \underline{$0.713$} & $0.360$\textsuperscript{$\dagger$} & $0.353$ & $0.500$ & \underline{$0.383$} \\
CT-CHAT 8B, fine-tuned\,\ctinputtype{3D} \cite{hamamci2026generalist} & 0.26k & $0.675$ & $0.639$ & $0.600$ & $0.607$ & $0.403$\textsuperscript{$\dagger$} & $0.367$ & $0.499$ & $0.319$ \\
Med3DVLM-7B, fine-tuned\,\ctinputtype{3D} \cite{xin2025med3dvlmefficientvisionlanguagemodel} & 0.26k & $0.658$ & \underline{$0.762$} & $0.587$ & $0.653$ & $0.360$\textsuperscript{$\dagger$} & $0.420$ & $0.500$ & $0.330$ \\
M3D-LaMed-Phi-3-4B, fine-tuned\,\ctinputtype{3D} \cite{bai2024m3dadvancing3dmedical} & 0.26k & $0.666$ & $0.752$ & $0.540$ & $0.540$ & $0.430$\textsuperscript{$\dagger$} & $0.300$ & $0.500$ & $0.271$ \\
\midrule
\multicolumn{10}{@{}l}{\emph{Task-specific reference (nodule detection only)}} \\
MONAI nodule detector\,\ctinputtype{3D} \cite{monaiDetector,lin2017focal} & -- & $0.996$\textsuperscript{$\ddagger$} & $0.842$ & $0.967$\textsuperscript{$\ddagger$} & $0.698$\textsuperscript{$\star$} & $0.963$\textsuperscript{$\dagger$}\textsuperscript{$\ddagger$} & $0.927$\textsuperscript{$\ddagger$} & -- & -- \\
TotalSegmentator nodule model\,\ctinputtype{3D} \cite{wasserthal2023totalsegmentator} & -- & $0.965$\textsuperscript{$\ddagger$} & $0.734$ & $0.940$\textsuperscript{$\ddagger$} & $0.617$\textsuperscript{$\star$} & $0.927$\textsuperscript{$\dagger$}\textsuperscript{$\ddagger$} & $0.733$\textsuperscript{$\ddagger$} & -- & -- \\
\bottomrule
\end{tabular}
\end{table*}

ReViCT achieves the highest VLM scores across all six question types (\cref{tab:main_results}).
The specialist nodule tools were trained using LIDC, so their LIDC scores may be inflated by training--test overlap and are included only for completeness.
On ReX Regional Presence, ReViCT is comparable to the MONAI detector and outperforms the TotalSegmentator nodule model.

\subsection{Ablation Studies}
\label{sec:ablations}

ReViCT builds on NV-Reason-CT. We train a global-only configuration that follows ReViCT's training but answers from the $4$\,mm global volume $V_0$ alone. ReViCT uses the same global volume and adds local inspection during reasoning, acquiring local volumes sampled at $1$\,mm spacing. For comparison, we also fine-tune NV-Reason-CT on the same CT data with its original $2$\,mm whole-volume input (NV-FT).

We first test whether local inspection improves on global-only and NV-FT in \cref{sec:local_inspection_ablation}. We then examine the contributions of local image content and fine detail in \cref{sec:local_volume_controls}. \Cref{sec:region_selection} tests whether answers depend on where ReViCT inspects and whether a further inspection contributes. Finally, \cref{sec:generalization} evaluates the generalization of our mechanism.

\subsubsection{Effect of local inspection}
\label{sec:local_inspection_ablation}

\Cref{tab:internal_controlled} compares ReViCT with global-only, which reads the same global volume without local inspection, and with NV-FT, which reads the entire CT at $2$\,mm spacing, compared with $4$\,mm for the global volume $V_0$. We start with Regional Presence nodule questions, where the local volume is placed at the center of the region given in the question, isolating local inspection from the choice of location. ReViCT improves AUROC over global-only and NV-FT on LIDC and ReX. Relative to global-only,  ReViCT raises AUROC from $0.687$ to $0.948$ on LIDC and from $0.720$ to $0.872$ on ReX, also exceeding NV-FT ($0.872$ and $0.802$, respectively). This suggests that local inspection of the region helps more than encoding the entire CT at finer spacing, while using fewer visual tokens.

\begin{figure}[tbp]
\centering

\includegraphics[width=\linewidth]{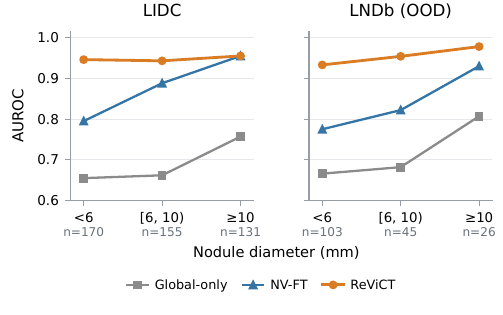}

\caption{Regional nodule presence AUROC by nodule size on the full LIDC test set and the out-of-distribution LNDb cohort from another hospital. LNDb is not used for fine-tuning. Each size group's positive questions are compared with all negatives in that cohort; $n$ in the figure gives the positive count. }
\label{fig:by_size}
\end{figure}

\Cref{fig:by_size} breaks down the LIDC and LNDb (OOD)\ comparisons by nodule size. The AUROC gain over NV-FT is largest for small nodules ($0.946$ versus $0.795$ for LIDC nodules below $6$\,mm), whereas ReViCT and NV-FT both   reach $0.955$ on LIDC nodules of at least $10$\,mm. This suggests that local inspection helps reveal small nodules, while offering less benefit for larger nodules that NV-FT can already discern.

The Regional Presence results above use local volumes at given region centers. To test whether the advantage over NV-FT depends on these supplied locations, we keep ReViCT and the questions fixed and let it choose where to inspect (\cref{tab:placement}). AUROC falls from $0.948$ to $0.935$ on LIDC and from $0.872$ to $0.852$ on ReX, but remains above both global-only and NV-FT on both cohorts. For the other question types, which already require ReViCT to choose where to inspect, \cref{tab:internal_controlled} also shows higher scores for ReViCT than both global-only and NV-FT on Nodule Size, Nodule Attributes, Finding Type, Two-place Reasoning, and Regional Search. ReViCT therefore outperforms both global-only and NV-FT without relying on supplied inspection locations.

\begin{table*}[t]
\caption{ReViCT versus fine-tuned NV-Reason-CT and global-only on the full test sets. Released NV-Reason-CT is included for reference. Bold marks the best value and underline the second best. $\dagger$: Two-place Reasoning asks whether each of two regions contains a nodule; marked entries combine separate presence predictions for the two regions.}
\label{tab:internal_controlled}
\centering
\small
\setlength{\tabcolsep}{3.2pt}
\begin{tabular}{@{}lccccccccc@{}}
\toprule
  & & \multicolumn{2}{c}{Regional Presence} & \multicolumn{2}{c}{Regional Search} & Two-place & Size & Attributes & Finding Type \\
  & & \multicolumn{2}{c}{\footnotesize AUROC $\uparrow$} & \multicolumn{2}{c}{\footnotesize bal.\ acc.\ $\uparrow$} & {\footnotesize acc.\ $\uparrow$} & {\footnotesize acc.\ $\uparrow$} & {\footnotesize bal.\ acc.\ $\uparrow$} & {\footnotesize bal.\ acc.\ $\uparrow$} \\
\cmidrule(lr){3-4}\cmidrule(lr){5-6}
Model & Mean tokens & LIDC & ReX nod. & LIDC & ReX & LIDC & LIDC & LIDC & ReX \\
\midrule
\multicolumn{10}{@{}l}{\emph{Reasoning-time inspection (ours)}} \\
\textbf{ReViCT} & 4.0k & $\mathbf{0.948}$ & $\mathbf{0.872}$ & $\mathbf{0.864}$ & $\mathbf{0.806}$ & $\mathbf{0.861}$ & $\mathbf{0.803}$ & $\mathbf{0.840}$ & $\mathbf{0.543}$ \\

\midrule
\multicolumn{10}{@{}l}{\emph{Whole-volume and global-only configurations}} \\
NV-Reason-CT (released) & 13.8k & $0.748$ & $0.731$ & $0.738$ & $0.652$ & $0.431$\textsuperscript{$\dagger$} & $0.500$ & $0.353$ & $0.390$ \\
NV-Reason-CT (fine-tuned) & 13.8k & \underline{$0.872$} & \underline{$0.802$} & \underline{$0.792$} & \underline{$0.786$} & \underline{$0.651$}\textsuperscript{$\dagger$} & \underline{$0.689$} & \underline{$0.616$} & \underline{$0.508$} \\
Global-only $4$\,mm & 1.7k & $0.687$ & $0.720$ & $0.624$ & $0.738$ & $0.415$\textsuperscript{$\dagger$} & $0.491$ & $0.599$ & $0.448$ \\
\bottomrule
\end{tabular}
\end{table*}

\subsubsection{Image content and detail of local volumes}
\label{sec:local_volume_controls}

We next test whether answers depend on local image content. Keeping the model and questions fixed, we replace the local volume with a blank volume containing no anatomical structures, preserving the shape and visual-token count. AUROC drops to $0.691$ on LIDC and $0.715$ on ReX, comparable to global-only ($0.687$ and $0.720$; \cref{tab:placement}). Inspection benefits therefore depend on local image content; retaining the inspection request and extra visual tokens alone does not preserve the gain.

\begin{table}[t]
\caption{Effect of local-volume placement and content on nodule Regional Presence AUROC. The first four rows use the same  ReViCT  and the same questions. Bold and underline mark the highest  and second-highest AUROCs per column.}
\label{tab:placement}
\centering
\small
\setlength{\tabcolsep}{4pt}
\begin{tabular}{@{}lcc@{}}
\toprule
Local volume / model & LIDC & ReX nodules \\
\midrule
Given region center & $\mathbf{0.948}$ & $\mathbf{0.872}$ \\
Location selected by ReViCT & \underline{$0.935$} & \underline{$0.852$} \\
Blank local volume & $0.691$ & $0.715$ \\
Random location & $0.587$ & $0.656$ \\
\midrule
NV-Reason-CT (fine-tuned) & $0.872$ & $0.802$ \\
Global-only (no local volume) & $0.687$ & $0.720$ \\
\bottomrule
\end{tabular}
\end{table}

Local inspection can help both by re-encoding a selected region and by acquiring finer image detail. To separate these contributions, we take local volumes from three sources: the $4$\,mm global volume, which adds no new source detail; NV-FT's $2$\,mm input; and the original CT sampled at $1$\,mm. Each local volume is encoded and its visual tokens are added to the reasoning sequence. Location, physical extent, and visual-token count remain fixed across settings; each is trained separately with the same curriculum.

\begin{figure}[tbp]
\centering
\includegraphics[width=\linewidth]{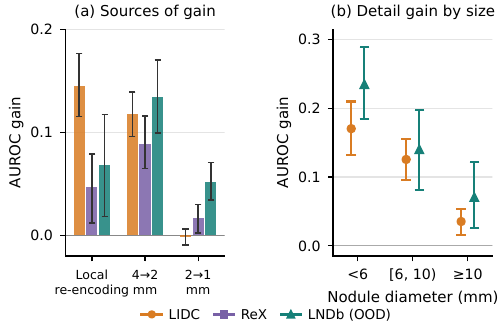}
\caption{Effect of the source of local image detail. (a) AUROC gains from local re-encoding and finer sources. (b) Gain by nodule size: $\mathrm{AUROC}_{1\,\mathrm{mm}}-\mathrm{AUROC}_{4\,\mathrm{mm}}$. ReX is omitted from (b) because it lacks nodule diameter annotations. Error bars: $95\%$ paired CIs.}
\label{fig:local_detail}
\end{figure}

Both re-encoding and finer source detail contribute (\cref{fig:local_detail}(a)). Re-encoding alone already helps: local volumes     cropped from the $4$\,mm global volume improve AUROC over global-only by $0.145$ on LIDC, $0.047$ on ReX, and $0.069$ on the OOD cohort LNDb. Finer source detail then adds to this gain while re-encoding stays the same: changing the source from $4$ to $2$\,mm adds $0.118$, $0.089$, and $0.134$, respectively, and changing it from $2$ to $1$\,mm adds a further $0.016$ on ReX and $0.052$ on LNDb, while LIDC remains comparable. This last difference may reflect source slice thickness: $91\%$ of LIDC test scans have slices thicker than $1$\,mm, whereas all evaluated LNDb scans have $1$\,mm slices.

The $2$\,mm setting also tests whether ReViCT's advantage over NV-FT merely reflects access to finer source data, since its local volumes are cropped from the same $2$\,mm input that NV-FT reads. Local inspection still exceeds NV-FT in this setting: $0.949$ versus $0.872$ on LIDC and $0.856$ versus $0.802$ on ReX. Its advantage over NV-FT therefore does not require finer source detail than NV-FT receives.

The gain from finer detail is largest for small nodules (\cref{fig:local_detail}(b)): changing the source from $4$ to $1$\,mm improves AUROC by $0.170$ for LIDC nodules below $6$\,mm, compared with $0.035$ for nodules of at least $10$\,mm. LNDb shows the same pattern. Finer source detail thus matters most for small nodules.

\subsubsection{Inspection location and further inspection}
\label{sec:region_selection}

We next test whether answers depend on where ReViCT inspects. On Regional Presence nodule questions, placing the local volume at a random location in the same lung lowers AUROC to $0.587$ on LIDC and $0.656$ on ReX, below both blank local volumes and global-only (\cref{tab:placement}). Where the local volume is placed therefore matters, and ReViCT's own selection is effective without supplied locations: it achieves AUROCs of $0.935$ on LIDC and $0.852$ on ReX, compared with $0.948$ and $0.872$ when the region centers are supplied.

Regional Search tests this selection further, since ReViCT must locate the queried finding itself. With its own selected locations, ReViCT correctly answers $0.915$ of positive questions on LIDC and $0.836$ on ReX. As references, annotation-guided placements that start at the queried finding give $0.965$ and $0.941$, and blank local volumes give $0.259$ and $0.563$. ReViCT's own selection is therefore effective: without supplied inspection locations, it obtains most of the gain that annotation-guided placement achieves over blank local volumes.

We then test whether a further inspection contributes to the answer. For a single inspection, \cref{sec:local_volume_controls} showed that the gain disappears when the local volume is replaced with a blank volume. We apply the same control to the second of two inspections. In Two-place Reasoning, ReViCT inspects the two queried regions in turn, and its answer counts as correct only if both regions are judged correctly. Replacing only the second local volume with a blank volume reduces this joint accuracy from $0.861$ to $0.529$ on LIDC and from $0.751$ to $0.513$ on our OOD cohort, LNDb. Scoring each region separately shows where the loss comes from: accuracy on the second region falls from $0.933$ to $0.581$ on LIDC and from $0.859$ to $0.575$ on LNDb, while accuracy on the first region is unchanged on LIDC ($0.923$) and remains similar on LNDb ($0.877$ versus $0.880$). ReViCT's further inspection is therefore effective: it acquires information about the second region that improves the final answer, while maintaining accuracy on the first region.

\subsubsection{OOD cohort and another organ}
\label{sec:generalization}

We finally evaluate ReViCT beyond its training cohorts and beyond the lungs. On the OOD cohort LNDb,    ReViCT choosing its own inspection locations achieves $0.925$ Regional Presence AUROC, compared with $0.691$ for global-only and $0.811$ for NV-FT. After the models are adapted to liver CT from the Medical Segmentation Decathlon (MSD) \cite{antonelli2022medical},    ReViCT reaches $0.899$ AUROC on liver-lesion Regional Presence, compared with $0.755$ for global-only and $0.878$ for NV-FT. As with lung nodules (\cref{fig:by_size}),    its AUROC advantage over NV-FT is greater for smaller liver lesions ($0.820$ vs.\ $0.761$ for lesions below $10$\,mm \cite{kamath2019ct}). In both experiments, ReViCT uses one quarter of NV-FT's visual tokens. The benefit of local inspection thus carries over to an unseen cohort and to another organ.

\subsection{Visual-Token Efficiency}
\label{sec:inspection_analysis}
\label{sec:budget_resolution}

Our primary efficiency metric is visual-token count because visual tokens often dominate language-model input, making them a major source of computation and memory use~\cite{chen2024image,yang2026visionziplongerbetternecessary}.  Volumetric CT models face the same bottleneck: preserving spatial detail produces large visual inputs that are costly for the language model to process~\cite{suprijadi2026resolution,fang2026photon}. Following AdaptVision~\cite{lin2026adaptvision}, the count per question includes the initial visual input and all new crops or volumes acquired during reasoning. For every model, identical visual inputs count once per question, benefiting models that reuse an input across calls; distinct inputs count separately even when they overlap. 

Tables~\ref{tab:main_results} and~\ref{tab:internal_controlled} report mean visual-token counts alongside answer quality. For a same-backbone comparison, Table~\ref{tab:visual_token_cost} gives scores and token counts for ReViCT and NV-FT ($2$\,mm). ReViCT scores higher on all six question types with less than half the visual tokens.

\begin{table}[tbp]
\caption{Answer scores ($\uparrow$) with  visual-token counts ($\downarrow$) in parentheses, on the full LIDC and ReX test sets using \cref{tab:internal_controlled}'s metrics. Search token counts are averages. Per row, bold marks the highest score and underline the lowest token count. $\dagger$: NV-FT combines separate answers for the two regions; their identical whole-volume input is counted once.}
\label{tab:visual_token_cost}
\centering
\small
\setlength{\tabcolsep}{0pt}
{
\begin{tabular}{@{}l@{\hspace{6pt}}r@{\,(}r@{)\hspace{6pt}}r@{\,(}r@{)\hspace{6pt}}r@{\,(}r@{)}@{}}
\toprule
Question/cohort & \multicolumn{2}{c}{ReViCT} & \multicolumn{2}{c}{NV-FT {\scriptsize($3$\,mm)}} & \multicolumn{2}{c}{NV-FT {\scriptsize($2$\,mm)}} \\
\midrule
Presence/LIDC & $\mathbf{0.948}$ & $\underline{3456}$ & $0.751$ & $4096$ & $0.872$ & $13824$ \\
Presence/ReX nod. & $\mathbf{0.872}$ & $\underline{3456}$ & $0.760$ & $4096$ & $0.802$ & $13824$ \\
\midrule
Search/LIDC & $\mathbf{0.864}$ & $6078$ & $0.697$ & $\underline{4096}$ & $0.792$ & $13824$ \\
Search/ReX & $\mathbf{0.806}$ & $5960$ & $0.776$ & $\underline{4096}$ & $0.786$ & $13824$ \\
\midrule
Two-place/LIDC & $\mathbf{0.861}$ & $5184$ & $0.475$ & $\underline{4096}$\rlap{\kern0.35em\textsuperscript{$\dagger$}} & $0.651$ & $13824$\rlap{\kern0.35em\textsuperscript{$\dagger$}} \\
Size/LIDC & $\mathbf{0.803}$ & $\underline{3456}$ & $0.542$ & $4096$ & $0.689$ & $13824$ \\
Attributes/LIDC & $\mathbf{0.840}$ & $\underline{3456}$ & $0.572$ & $4096$ & $0.616$ & $13824$ \\
Finding Type/ReX & $\mathbf{0.543}$ & $\underline{3456}$ & $0.526$ & $4096$ & $0.508$ & $13824$ \\
\bottomrule
\end{tabular}
}
\end{table}

\label{sec:stopping}

We then test whether whole-volume encoding can match this answer quality at a comparable average visual-token budget.  We evaluate NV-Reason-CT fine-tuned on entire CTs sampled at $3$\,mm isotropic voxel spacing, yielding $4{,}096$ visual tokens per question. ReViCT still scores higher on all six question types. On Two-place Reasoning, the $3$\,mm model uses fewer tokens than ReViCT ($4{,}096$ versus $5{,}184$) but  is much less accurate ($0.475$ versus $0.861$). At a comparable visual-token budget, local inspection therefore yields better answers than whole-volume encoding.

\section{Conclusions}
\label{sec:limitations}

ReViCT's adaptive 3D inspection during reasoning improves answers across six question types with fewer visual tokens than whole-volume encoding using the same backbone. By returning to the original CT, it acquires local detail as reasoning unfolds. Both focused re-encoding and finer source detail contribute, particularly for small nodules. These results support acquiring fine 3D detail where needed rather than encoding the entire CT at fine spacing.

\section*{LLM Usage Statement}
OpenAI GPT models and Codex, and Anthropic Claude, assisted with manuscript drafting and editing, literature checks, code development, analysis-script preparation, and figure design.
The authors retain responsibility for the scientific claims, references, and reported results.

{
\small
\bibliographystyle{ieeenat_fullname}
\bibliography{references}
}
\end{document}